\documentclass[11pt,letterpaper]{mystyle}

\usepackage{textcomp}
\usepackage{graphicx}
\usepackage{fancyhdr}
\usepackage{tikz}
\usepackage{gensymb}
\usepackage[utf8]{inputenc}
\usepackage[T1]{fontenc}
\usepackage[numbers,sort&compress]{natbib}
\usepackage{adjustbox}
\usepackage{siunitx}
\usepackage{breakurl}
\usepackage{fontawesome5}
\usepackage{lineno}
\usepackage[toc,page]{appendix}
\usepackage{marvosym}
\usepackage{longtable}
\usepackage{booktabs}
\usepackage{array}
\usepackage{multirow}
\usepackage{hyperref}
\usepackage[edges]{forest}
\usepackage{subcaption}
\usepackage{soul}
\usepackage{tabularx}
\usepackage{amsfonts}
\usepackage{nicefrac}
\usepackage{microtype}
\usepackage{xcolor}
\usepackage{colortbl}
\usepackage{enumitem}
\usepackage{amssymb}
\usepackage{wrapfig}
\usepackage{courier}
\usepackage{bxcoloremoji}
\usepackage{CJKutf8}
\usepackage{ragged2e}
\usepackage{threeparttable}
\usepackage{float}
\usepackage{caption}
\usepackage{placeins}
\DeclareCaptionLabelSeparator{naturepipe}{\enspace\textbar\enspace}
\usepackage{listings}

\fancypagestyle{headstyle}{
    \fancyhead[L]{}
    \fancyhead[C]{\small\itshape Language Model Personas}
    \fancyhead[R]{}
    
}

\newcommand{\figpanelref}[2]{%
  Fig.~\hyperref[#1]{\ref*{#1}#2}%
}

\definecolor{hidden-red}{RGB}{205,44,36}
\definecolor{hidden-blue}{RGB}{194,232,247}
\definecolor{hidden-orange}{RGB}{243,202,120}
\definecolor{hidden-green}{RGB}{34,139,34}
\definecolor{hidden-pink}{RGB}{255,245,247}
\definecolor{hidden-black}{RGB}{20,68,106}
\definecolor{purple}{RGB}{144,153,196}
\definecolor{yellow}{RGB}{255,228,123}
\definecolor{hidden-yellow}{RGB}{255,248,203}
\definecolor{tkcolor}{RGB}{224,223,255}
\definecolor{darkblue}{rgb}{0,0.40,0.75}
\hypersetup{colorlinks=true,citecolor=darkblue,linkcolor=darkblue,urlcolor=darkblue}

\newcolumntype{Y}{>{\raggedright\arraybackslash}X}
\title{Language model personas express traits despite attenuated person--situation dynamics}

\author{
  Qingyue Cai$^{1,\dagger}$,
  Xixian Yong$^{2,\dagger}$,
  Jianxun Lian$^{3}$,
  Liming Jiang$^{3}$,
  Xiao Zhou$^{2,*}$\\
  \vspace{6pt}
  {\fontsize{9}{10}\selectfont
  $^1$ School of Statistics, Renmin University of China, Beijing 100872, China}\\
  \vspace{-6pt}
  {\fontsize{9}{10}\selectfont
  $^2$ Gaoling School of Artificial Intelligence, Renmin University of China, Beijing 100872, China}\\
  \vspace{-6pt}
  {\fontsize{9}{10}\selectfont
  $^3$ Microsoft Research Asia, Beijing 100080, China}
}

\begin{document}

\begin{abstract}

Large language models are increasingly used as synthetic participants and human proxies in behavioural and social research, but whether prompted personas reproduce stable person-specific responses across situations remains unclear. Here we compare 600 identity-based personas for each of 11 model variants spanning seven language model families with 622 human participants across 62 matched situations. Prompted personas express recognisable trait differences, yet their personality states occupy a narrower and descriptively more socially desirable region of state space, show more trait-modular situation--state organisation in most models, and exhibit attenuated person-specific situational reactivity. In an open-weight model, trait information remains decodable but shows little situation-dependent reconfiguration, while perturbing trait-associated sparse features produces no more selective effects than matched random-feature controls. These findings show that personality-consistent expression does not by itself establish functional fidelity to human person--situation dynamics, limiting the use of prompted personas as proxies in simulations requiring behavioural heterogeneity.

\vspace{2mm}

{\fontsize{9}{10}\selectfont
$^\dagger$These authors contributed equally to this work.\\
$^*$Corresponding author: x.zhou331@gmail.com
}

\vspace{1mm}
\end{abstract}

\maketitle
\pagestyle{headstyle}
\thispagestyle{empty}

\vspace{2em}

\begin{figure}[!t]
\centering
\includegraphics[width=\textwidth]{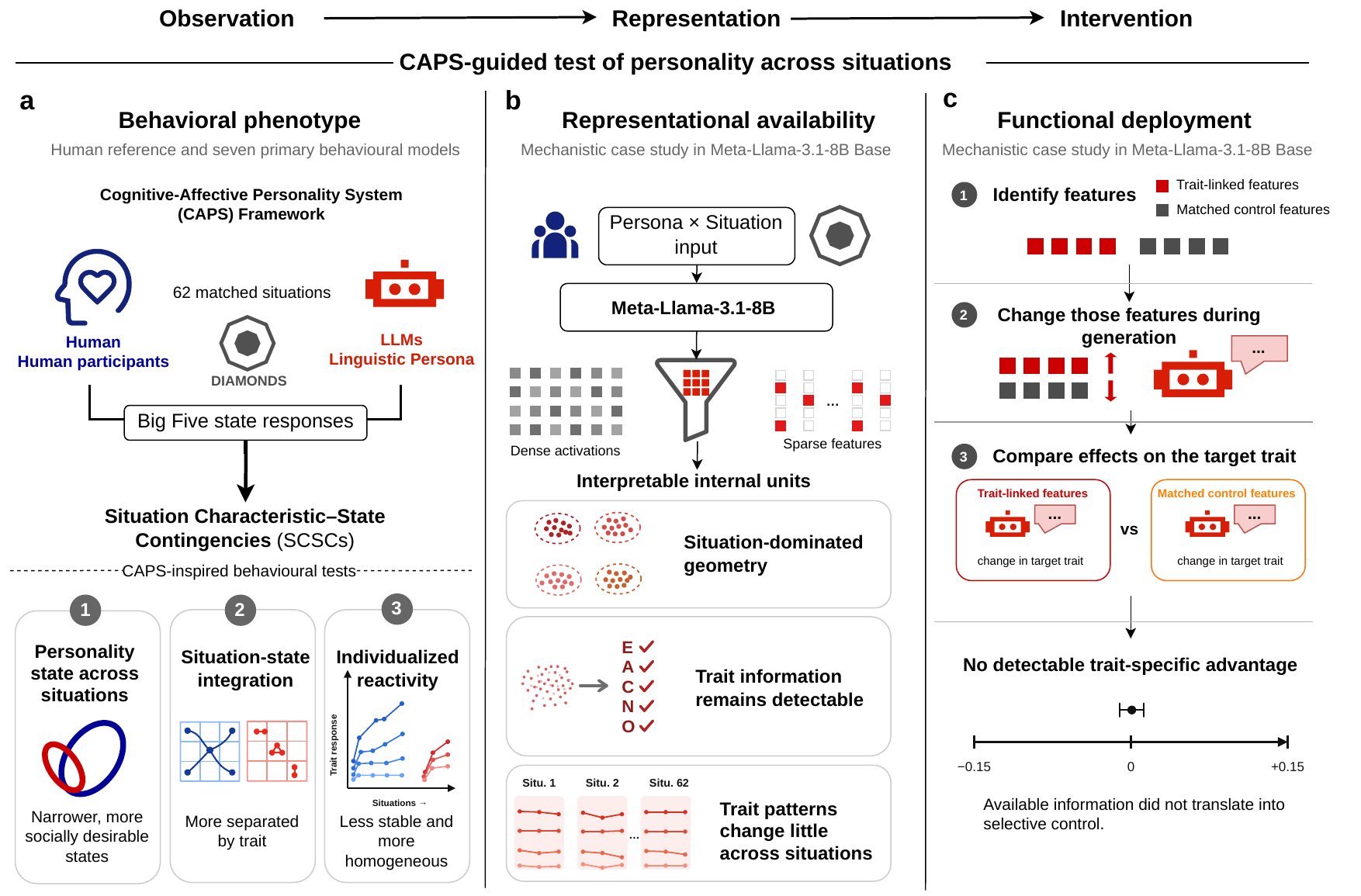}
\caption{\textbf{Framework for testing the functional organisation of personality in language model personas.}
\textbf{a}, Behavioural comparison of situation-conditioned Big Five states from human participants and prompted personas across 62 matched situations characterised by the eight DIAMONDS dimensions~\cite{rauthmann2014diamonds} (Duty, Intellect, Adversity, Mating, pOsitivity, Negativity, Deception and Sociality). Analyses quantify state range and direction, situation--state  and person-specific situational reactivity.
\textbf{b}, Representation-level analysis of persona and situation information in Meta-Llama-3.1-8B Base, including trait decodability and cross-situational variation in trait-related patterns.
\textbf{c}, Intervention-level comparison of trait-associated sparse features with activation- and magnitude-matched random-feature controls to test trait-specific effects.}
\label{fig:framework}
\end{figure}

Large language models (LLMs) are increasingly used as simulated social actors across the behavioural and social sciences~\cite{Grossmann2023AISocialScience,
Demszky2023LLMsPsychology}, and have been proposed as proxies~\cite{karetnikov2026large} or even substitutes for human participants~\cite{Dillion2023ReplaceHumanParticipants}. Persona prompting offers a simple way to introduce individual differences into such simulations by eliciting language consistent with an assigned identity, biography or personality profile~\cite{Shanahan2023RolePlay,
SerapioGarcia2025PsychometricFramework}. Evidence for the behavioural fidelity of these simulations, however, is mixed. Models trained specifically on human behavioural data can predict a broad range of cognitive responses~\cite{Binz2025Centaur}, whereas large-scale replications with general-purpose LLMs reproduce main experimental effects more reliably than interactions between experimental factors~\cite{Cui2025ScenarioReplication}.
For applications that depend on heterogeneous simulated people, however, reproducing aggregate experimental effects is not enough: simulated individuals must differ reproducibly in how they respond as circumstances change. Otherwise, surface-level diversity may create the appearance of population heterogeneity without reproducing the stable behavioural differences such simulations aim to capture. Whether persona prompting yields stable, person-specific situational reactivity remains unclear.

Psychological research on human personality provides a natural benchmark for evaluating this distinction. This literature distinguishes relatively stable personality traits from momentary states and shows that individuals exhibit reproducible patterns of within-person variation across situations~\cite{Fleeson2001Density,Fleeson2015WholeTrait,
Jayawickreme2021PersonalityDynamics,Shoda1994Intraindividual}. The Cognitive--Affective Personality System (CAPS), for example, proposes that situational features activate organized cognitive--affective processes that shape states and behaviour~\cite{Mischel1995CAPS}. Within these accounts, personality coherence is reflected not only in average trait levels, but also in stable, person-specific patterns of response across situations. These patterns correspond to the classic ``if situation, then response'' signatures of personality~\cite{Shoda1994Intraindividual}; related work quantifies situation characteristic--state contingencies (SCSCs), linking situational characteristics to momentary personality states~\cite{Kuper2022Contingencies}.

Most studies assessing personality in LLMs have focused on questionnaire scores, trait induction or role consistency~\cite{Jiang2023PersonalityPLM,
SerapioGarcia2025PsychometricFramework,Huang2024HumanityLLM,
Kovac2024RoleStability}. Such approaches can reveal recognizable trait expression, but they do not establish whether an assigned identity produces stable, person-specific response patterns across situations. We therefore asked whether prompted identities yield stable, person-specific situational reactivity. To test this, we evaluated 600 identity-based personas for each of 11 model variants spanning seven LLM families across 62 situations, comparing their responses with those of 622 human participants. We quantified the range and direction of personality states, the multivariate structure of situation–state contingencies and the stability of person-specific situational reactivity (\figpanelref{fig:framework}{a}). Across the models tested, prompted personas expressed recognizable trait differences but exhibited attenuated person--situation dynamics relative to humans. In an open-weight model, trait information remained decodable from internal representations, yet causal perturbations provided no evidence that it functioned as a stable, trait-specific control signal across situations (\figpanelref{fig:framework}{b,c}). Together, these findings distinguish personality-consistent expression from the person--situation organisation observed in humans.
\section{Results}

\subsection{Compressed and displaced personality-state space}

We first asked whether prompted personas reproduced the range and organization of personality states observed in humans across situations. Given the multivariate nature of personality states, we compared the joint distribution of the five Big Five dimensions across 62 matched situations, considering both its extent and location relative to the human reference.

\begin{figure}[!htbp]
\centering
\includegraphics[
    width=\textwidth,
    keepaspectratio
]{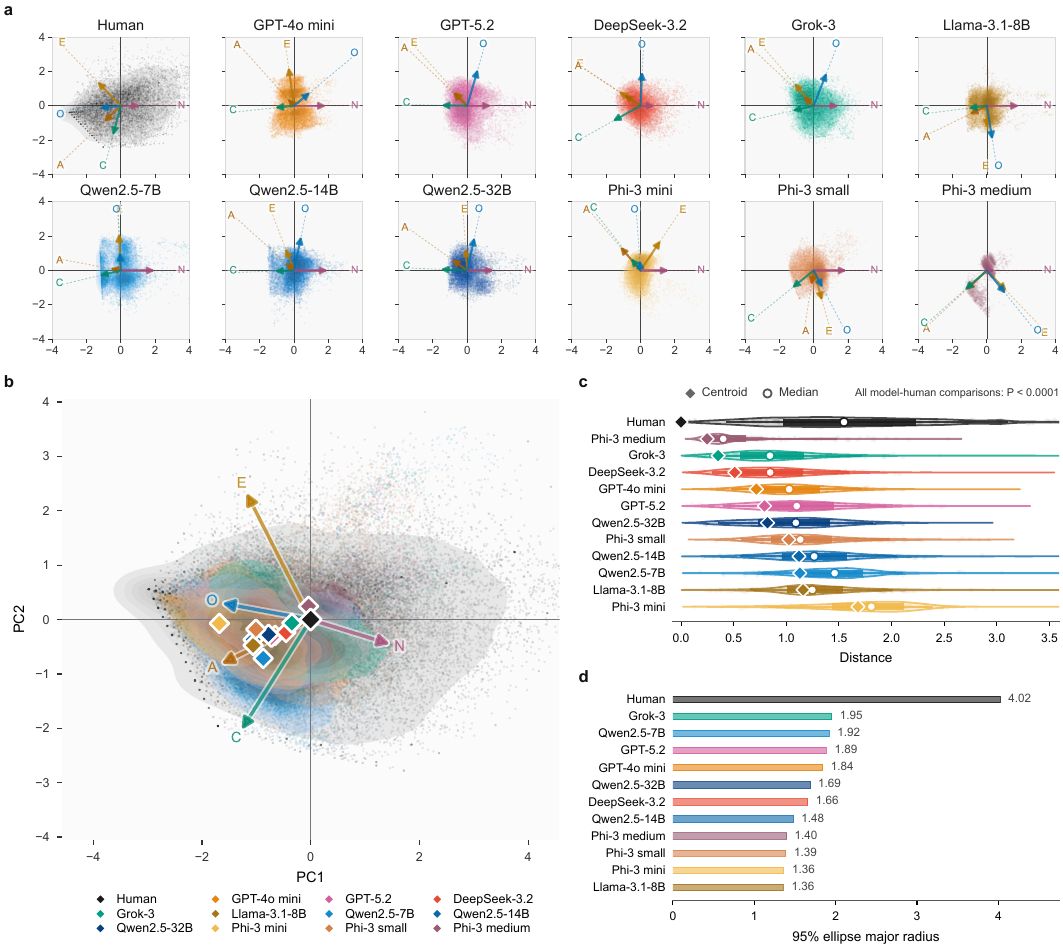}
\caption{\textbf{Joint personality-state geometry in humans and language model personas.}
\textbf{a}, Separate PCA projections of human-standardized Big Five state profiles for humans and each model. Points denote observations, contours show densities and arrows indicate loadings for Extraversion (E), Agreeableness (A), Conscientiousness (C), Neuroticism (N) and Openness (O).
\textbf{b}, Human and model observations projected into a common PCA space fitted only to human responses; contours show density and diamonds mark source centroids.
\textbf{c}, Euclidean distances from the human centroid in the first two human-derived components. Diamonds and circles mark source-centroid distances and medians, respectively; thin lines span the 5th--95th percentiles and thick segments show interquartile ranges. Centroid differences were assessed using two-dimensional, person-cluster-robust Wald tests accounting for repeated profiles within participants or personas (\(n_{\mathrm{H}} = 25,706\) profiles from 622 participants; \(n_{\mathrm{m}} = 37,200\) profiles from 600 personas per model). All 11 comparisons yielded Holm-adjusted \(P < 0.0001\). Whole-person bootstrap sensitivity analyses are reported in Supplementary Information, Section~D.6 and Table~S27.
\textbf{d}, Major radius of the 95\% covariance ellipse in the same space. Centroid and ellipse summaries use the complete datasets; subsampling was used only to render dense point clouds and contours.}
\label{fig:pca_individual}
\end{figure}

Separate PCA projections for each source revealed structured multivariate variation in both human participants and prompted personas (\figpanelref{fig:pca_individual}{a}). For direct comparison, we standardized each state dimension to the human reference distribution and projected all observations into a common PCA space fitted only to human responses. The first two components together explained 70.5\% of the variance in human states
(\figpanelref{fig:pca_individual}{b}). Within this shared space, model distributions were consistently displaced
from the human centroid (\figpanelref{fig:pca_individual}{b,c}) and showed markedly reduced spread relative to the human distribution (\figpanelref{fig:pca_individual}{b,d}). Across the 11 model variants, the major radius of the 95\% covariance ellipse was only 34--49\% of the human value (\figpanelref{fig:pca_individual}{d}; Supplementary Table~S6). Centroid displacement remained statistically significant after accounting for within-individual dependence (person-cluster-robust Wald tests; all Holm-adjusted $P<0.0001$; Supplementary Information, Section~D.6 and Table~S27). Prompted personas therefore exhibited substantial personality-state variation, but within a more restricted region of the joint state space.

The displacement also followed a consistent direction. Relative to the Big Five loading directions derived from human responses, model centroids tended towards regions associated with higher extraversion, agreeableness, conscientiousness and openness, and lower neuroticism (\figpanelref{fig:pca_individual}{b}). This pattern was descriptively consistent with a more socially desirable personality-state profile. Importantly, this was a population-level displacement of the joint state distribution across matched situations and should not be interpreted as a within-person shift from each persona's baseline trait profile. Overall, prompted personas occupied a personality-state space that was both narrower and systematically displaced relative to the human reference.

\subsection{More trait-modular situation--state structure}

We next asked whether prompted personas reproduced the coupling between situational characteristics and personality states observed in humans, and whether these contingencies were similarly organized across personality
domains. To characterize this structure, we jointly analysed all 40 SCSC indices defined by five Big Five state dimensions and eight situational dimensions using factor analysis. Definitions and factor-analytic diagnostics are provided in Supplementary Tables~S7--S9.

\begin{figure}[!htbp]
\centering
\includegraphics[width=\textwidth]{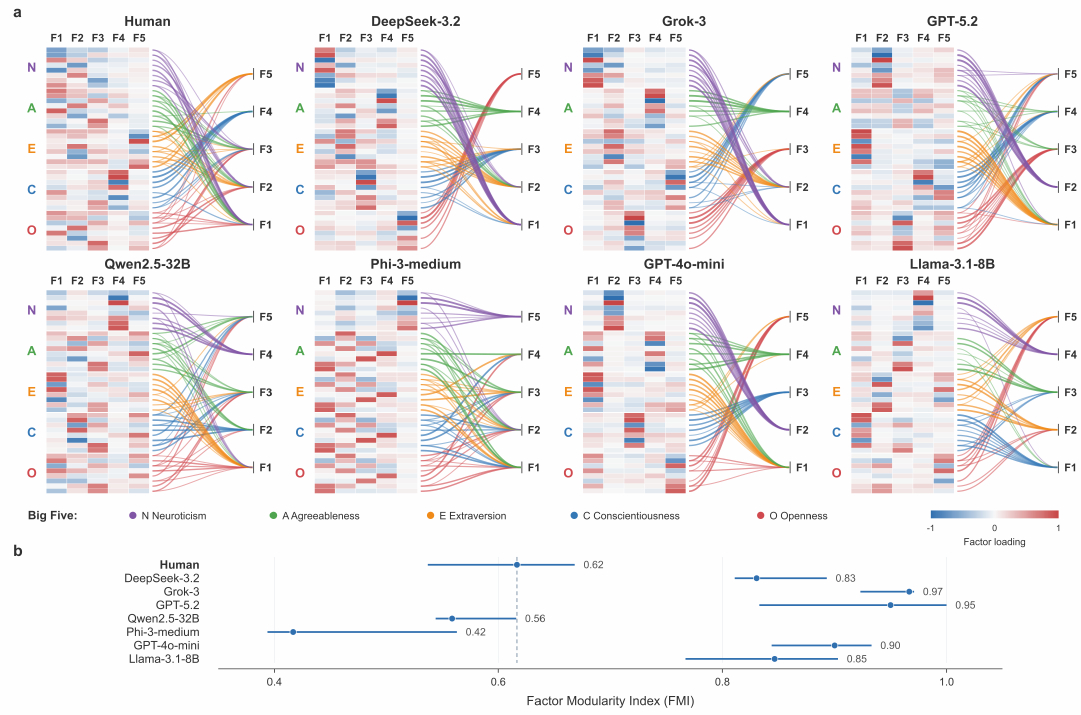}
\caption{\textbf{Trait modularity of situation--state contingencies in humans and language model personas.}
\textbf{a}, Factor-loading heatmaps and trait-to-factor flow diagrams for 622 human participants and seven representative model variants, with 600 personas per model. Each analysis used 40 person-level situation characteristic--state contingency (SCSC) indices defined by five Big Five state dimensions and eight situational dimensions, with a five-factor solution. Heatmaps show factor loadings. For visualisation, flows show loadings with absolute magnitude greater than 0.30 and are coloured by Big Five domain. The Factor Modularity Index (FMI) was calculated separately using an absolute loading threshold of 0.50. Factor labels (F1--F5) and loading signs are source-specific; no cross-source reordering or sign alignment was applied, and identically numbered factors do not imply correspondence across datasets.
\textbf{b}, Factor Modularity Index (FMI), with higher values indicating greater within-factor trait purity. Points show full-sample estimates and horizontal bars indicate 95\% bootstrap
confidence intervals using the percentile method, based on 200 participant- or persona-level resamples, as applicable; the dashed line marks the human full-sample estimate (FMI = 0.62).}
\label{fig:factor}
\end{figure}

In human participants, the 40 SCSC indices yielded factors with substantial loadings distributed across multiple Big Five domains (\figpanelref{fig:factor}{a}). Thus, situation--state contingencies showed cross-domain structure rather than partitioning cleanly by trait. Model personas generally showed a more trait-modular organization, with high-loading SCSC indices within individual factors more often drawn from the same Big Five domain.

We quantified this organization using the Factor Modularity Index (FMI), for which higher values indicate greater within-factor trait purity. The human FMI was 0.62, whereas five of the seven representative model variants had values
above 0.80 (\figpanelref{fig:factor}{b}). Qwen2.5-32B (FMI = 0.559) and Phi-3-medium (FMI = 0.417) were exceptions, with FMI point estimates below the human reference and greater cross-trait mixing than the other model variants. Thus, in most models tested, situation--state contingencies were organized within more sharply separated trait domains than in humans. Complete factor-loading plots, FMI estimates and bootstrap intervals, loading-threshold sensitivity analyses, and split-half congruence results are provided in Supplementary Fig.~S2 and Supplementary Tables~S10--S12.

\subsection{Attenuated person-specific situational reactivity}

We next asked whether prompted personas exhibited reliable, person-specific differences in how their personality states changed with situational characteristics. For each of the 40 Big Five state--DIAMONDS pairings, we fitted source-specific multilevel random-intercept and random-slope models and quantified both the reliability and magnitude of between-individual variation in situational sensitivity.

\begin{figure}[!htbp]
\centering
\includegraphics[width=\textwidth]{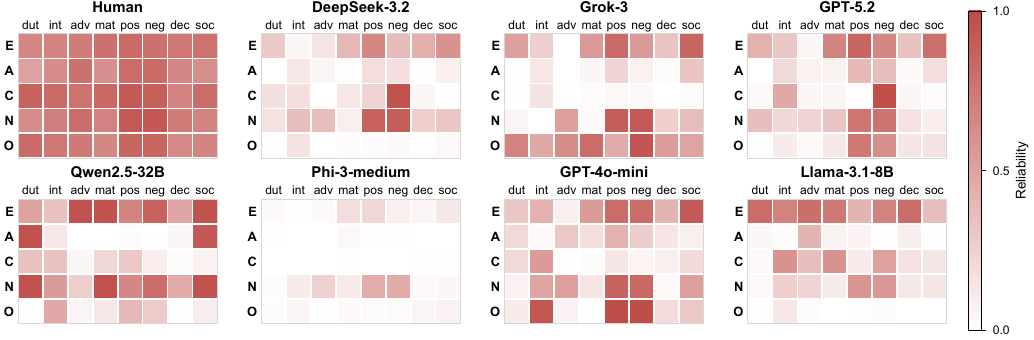}
\caption{\textbf{Person-specific differences in situational reactivity are less reliable in prompted personas than in humans.} Heatmaps show reliability estimates for 622 human participants and 600 personas in each of seven representative model variants. Rows denote the five Big Five state dimensions and columns the eight DIAMONDS
situation dimensions (dut, Duty; int, Intellect; adv, Adversity; mat, Mating; pos, Positivity; neg, Negativity; dec, Deception; soc, Sociality). Each cell shows the reliability of between-individual differences in the corresponding situation--state random slope. Higher values indicate more reliable person-specific differences in situational sensitivity.}
\label{fig:reliability}
\end{figure}

Human participants showed broadly high reliability across the 40 state--situation pairings, with most estimates ranging from 0.62 to 0.92 (Fig.~\ref{fig:reliability}). By contrast, reliability estimates for prompted personas were substantially reduced, with many approaching zero and only isolated higher values across the state--situation matrix. Thus, between-persona differences in situational sensitivity were less reliably distinguishable from residual variation than the corresponding between-person differences in humans. Complete reliability heatmaps for all model variants are provided in Supplementary Fig.~S3.

\begin{figure}[htbp]
\centering
\includegraphics[width=\textwidth]{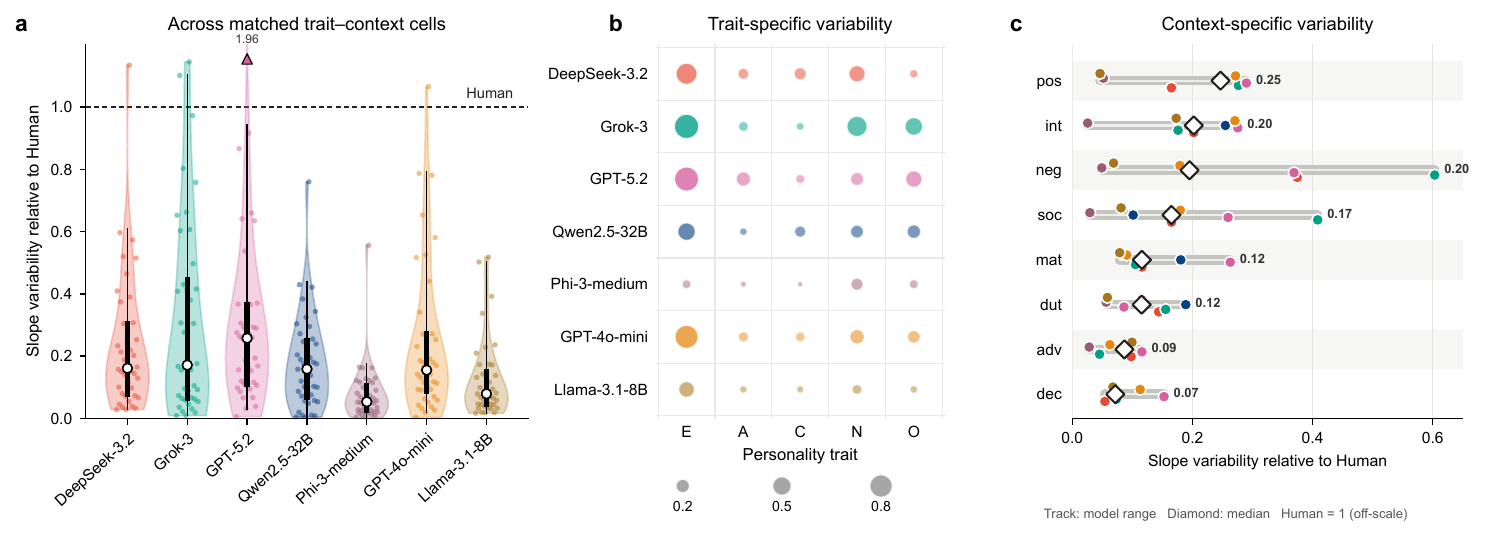}
\caption{\textbf{Between-persona variability in situational reactivity is attenuated relative to humans.} Relative variability is the fitted random-slope standard deviation for each model divided by the corresponding human value (human = 1). \textbf{a}, Distributions across 40 matched Big Five state--DIAMONDS pairings for seven representative model variants ($n=600$ personas per model; humans, $n=622$). Points denote pairings, white circles mark medians, thick bars show
interquartile ranges and the dashed line marks the human reference; the triangle indicates an off-scale value of 1.96. \textbf{b}, Big Five-specific relative variability; bubble size denotes the median across eight DIAMONDS dimensions. \textbf{c}, Situation-specific relative variability; coloured points show model-specific medians across five Big Five state dimensions, grey tracks span models, diamonds mark across-model medians and labels give their values. The human reference lies outside the plotted range.}
\label{fig:combined_random_slopes_trait_by_context}
\end{figure}

Reliability, however, does not quantify the magnitude of between-individual heterogeneity. We therefore compared the fitted random-slope standard deviation in each model with the corresponding human value, defining the human reference as 1. Model diagnostics and sensitivity to the random-effects covariance specification are reported in Supplementary Information, Section~F.4. Across all seven representative model variants, relative variability across the 40 matched state--situation pairings was concentrated well below this reference (\figpanelref{fig:combined_random_slopes_trait_by_context}{a}). Person-specific differences in situational sensitivity were therefore substantially smaller among prompted personas than among human participants.

This attenuation was broad across all five Big Five state dimensions
(\figpanelref{fig:combined_random_slopes_trait_by_context}{b}) and all eight DIAMONDS dimensions
(\figpanelref{fig:combined_random_slopes_trait_by_context}{c}). Its magnitude nevertheless varied across situational characteristics: the across-model median relative variability ranged from 0.07 for Deception to 0.25 for Positivity, remaining well below the human reference for every DIAMONDS dimension. A small number of state--situation pairings approached or exceeded the human benchmark, indicating that substantial persona-specific variation was not entirely absent. These exceptions, however, did not yield broadly differentiated patterns of situational reactivity.

Together, these analyses distinguish population-level situation--state responsiveness from person-specific variation in those associations. In prompted personas, individual differences in situational sensitivity were both less reliable and smaller in magnitude than in humans. Thus, persona prompting elicited recognizable trait differences more readily than reliable person-specific differences in situational reactivity.

\subsection{Limited trait-specific causal control}

We next asked whether the behavioural differences between prompted personas and humans reflected missing persona information in internal representations or limited functional use of information that remained available. We analysed sparse representations in Meta-Llama-3.1-8B Base using a matched Top-$K$ sparse autoencoder (SAE), with identity-disjoint discovery ($n=427$) and held-out ($n=173$) sets.

\begin{figure}[!t]
\centering
\captionsetup{skip=5pt}
\includegraphics[width=\textwidth]{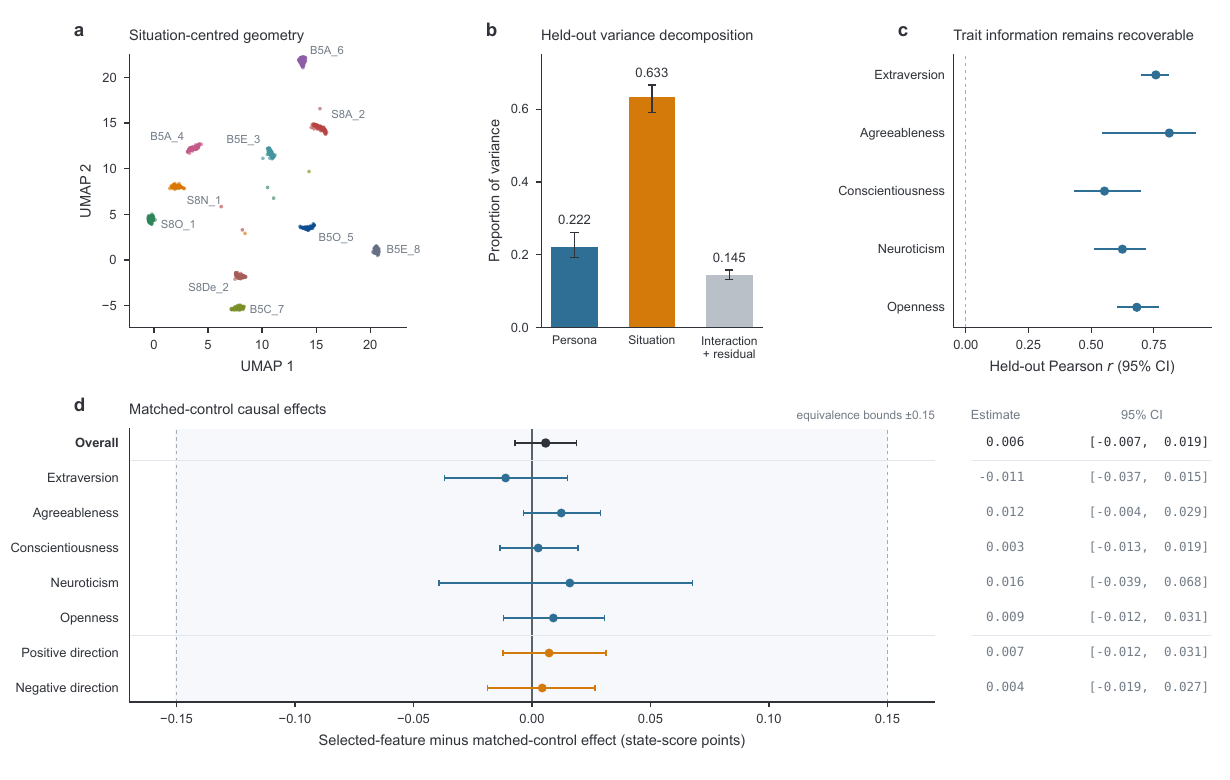}
\caption{\textbf{Trait information remains decodable but shows no selective causal advantage.} \textbf{a}, Fixed-seed descriptive UMAP of SAE representations for ten sampled situations and 80 personas per situation. Colours and labels identify situations; the projection was used for visualization only and not for inference. \textbf{b}, Proportion of held-out representational variance attributable to persona, situation and interaction plus residual variation in a 50-component PCA space fitted on the discovery set. Error bars denote 95\% crossed persona-by-situation bootstrap confidence intervals for 173 held-out personas across 62 situations. \textbf{c}, Pearson correlations between observed and ridge-decoded Big Five trait scores in 173 held-out personas. Feature sets, scaling and regularization were determined using 427 discovery personas; bars denote 95\% bootstrap confidence intervals. \textbf{d}, Signed target-feature minus matched-control effects on the targeted momentary-state domain. Points denote estimates and bars 95\% crossed persona-by-situation bootstrap confidence intervals; shading and dashed lines mark the prespecified equivalence region of $\pm0.15$ state-score points.}
\label{fig:sae_internal_functional}
\end{figure}

Situation was the dominant source of variation in held-out representations. A prespecified UMAP visualization showed clustering primarily by situation rather than persona (\figpanelref{fig:sae_internal_functional}{a}), with the same qualitative pattern observed across six deterministic resamples (Supplementary Fig.~S6). In a 50-component PCA space fitted on the discovery set, situation accounted for 0.633 of held-out variance (95\% bootstrap confidence interval, 0.590--0.667), compared with 0.222 for persona (0.193--0.262) and 0.145 for interaction plus residual variation (0.132--0.158; \figpanelref{fig:sae_internal_functional}{b}). Pairwise distances likewise showed that representations of the same persona across different situations were more distant than those of different personas within the same situation (Supplementary Table~S21). Together, these analyses indicate that internal representations varied more strongly with situation than with persona identity.

Yet persona information remained recoverable. Discovery analyses identified trait-associated sparse features across all five Big Five domains. Ridge decoders fitted on the discovery personas predicted held-out trait scores without refitting, with correlations of $r=0.553$--$0.812$ (all permutation-adjusted $q=0.0005$; \figpanelref{fig:sae_internal_functional}{c}). Most discovery-selected feature associations also replicated in held-out identities, although fewer remained independently associated with the target trait after adjustment for the other traits (Supplementary Table~S19). Thus, trait information generalized to unseen identities despite substantial overlap among trait-associated feature sets.

This trait information, however, showed little situation-dependent reconfiguration. Only a minority of prespecified trait--feature pairs showed trait-by-situation interactions after multiple-testing correction, and adding interaction terms yielded negligible gains over additive models in persona-grouped cross-validation (trait-level median $\Delta R^2=-0.00013$ to 0.00383; maximum feature-level $\Delta R^2=0.0263$; Supplementary Fig.~S7 and Supplementary Table~S23). Trait-associated representations were therefore detectable but changed little in trait-specific ways across situations.

We then tested whether these trait-associated features exerted selective causal control over generation. A separate calibration identified a perturbation magnitude sufficient to alter the behavioural assay, after which the intervention design was frozen and evaluated on 100 held-out personas not used for calibration across 12 situations (Supplementary Information, Sections~G.9--G.11). For each trait, discovery-selected features were shifted in positive and negative directions and compared with random features matched for activation rate, variability, intervention direction and effective residual-stream perturbation magnitude. Target-feature and matched-control perturbations altered at least one personality state at similar rates (42.67\% and 43.25\%, respectively; Supplementary Table~S24), confirming that both perturbation sets were behaviourally active.

The primary signed target-minus-control effect on the targeted state domain was 0.0058 state-score points (95\% crossed persona-by-situation bootstrap CI, $-0.0072$ to 0.0188; \figpanelref{fig:sae_internal_functional}{d}). This interval was fully contained within the prespecified equivalence bounds of $\pm0.15$, as were all trait-specific confidence intervals (Supplementary Table~S25). Trait-associated perturbations could therefore alter generation, but did not produce selective trait-directed effects beyond those of equally strong matched random-feature perturbations.

Together, these analyses reveal a dissociation between representational availability and functional deployment. In this model, trait information remained recoverable, yet showed little situation-dependent reconfiguration and no selective causal advantage over matched controls, providing no evidence that it functioned as a stable, trait-specific control signal for
situation-conditioned personality responses.
\FloatBarrier

\section{Discussion}

Prompted LLM personas expressed recognizable traits but showed attenuated person--situation dynamics compared with humans. Across models, personality states occupied a narrower and descriptively more socially desirable region of state space, and situation--state structure was often more trait-modular. Person-specific situational reactivity was also less reliable and smaller in magnitude than in humans. In an open-weight model, trait information remained recoverable from internal representations but showed little situation-dependent reconfiguration and no selective causal advantage over matched controls. Together, these findings distinguish recognizable trait expression from the person--situation organization observed in humans.

This distinction clarifies how personality in language models should be evaluated. In CAPS and related dynamic accounts, personality is expressed not only through average trait levels but through reproducible ``if situation, then state or behaviour'' relations~\cite{Mischel1995CAPS,Jayawickreme2021PersonalityDynamics,Fleeson2015WholeTrait}. Coherent trait expression therefore does not by itself establish coherent personality organization. Trait-consistent expression and person-specific situational reactivity are distinct validation targets. A persona may consistently express extraverted, agreeable or neurotic characteristics yet show weaker person-specific differentiation across situations.

The narrower and displaced state space we observed may partly reflect objectives used to train helpful and socially acceptable assistants. Alignment has been associated with socially desirable personality profiles in LLMs~\cite{Li2025PsychologicalSimulations}, while questionnaire scores across GPT models have likewise been reported to shift towards higher openness, conscientiousness and agreeableness, together with lower neuroticism~\cite{Sakai2026PersonalitySteering}. Our results extend this pattern from static questionnaire profiles to situation-conditioned personality states. Importantly, model responses were not simply uniform. They retained substantial structured variation, but this variation was often more sharply partitioned by Big Five domain than in humans, whereas between-persona differences in situational reactivity were markedly attenuated. This pattern echoes evidence that LLMs reproduce experimental main effects more reliably than interactions between experimental factors~\cite{Cui2025ScenarioReplication}, although neither finding establishes stable person-specific response organization. Instruction following, response-scale calibration and questionnaire semantics may also contribute to the observed differences.

The mechanistic analyses sharpen the distinction between representational availability and functional deployment. In the model and layer tested, trait information remained decodable despite situation accounting for substantially more representational variation, and trait-associated features showed little systematic reconfiguration across situations. Perturbing these features altered model responses, showing that the interventions were behaviourally active, but matched random-feature perturbations produced comparable effects. The selected features therefore did not provide privileged trait-specific control under the tested conditions. This does not imply that persona information lacks causal influence elsewhere in the network; rather, we found no evidence that recoverable trait information at the tested layer formed a stable, trait-specific control pathway for the measured situation-conditioned responses.

These findings help reconcile reports that language models can produce stable questionnaire profiles and coherent characters~\cite{Jiang2023PersonalityPLM,SerapioGarcia2025PsychometricFramework,Huang2024HumanityLLM,Kovac2024RoleStability} with evidence that self-description can dissociate from behaviour in downstream tasks~\cite{Han2025PersonalityIllusion}. Our results are consistent with prompted personas as locally sustained generative modes rather than fixed internal agents~\cite{Shanahan2023RolePlay}, and with evidence that distinct prompts can produce different language while preserving similar underlying response tendencies~\cite{Sourati2026HomogenizingEffect}. Decodable trait information therefore does not by itself establish a persistent functional organization capable of generating person-specific behavioural dynamics.

This distinction is especially important when personas are used as synthetic people rather than simply as characters. Persona prompting may suffice for stylistic variation, role-consistent dialogue or broad differences in expressed attitudes, but is less clearly sufficient when simulations depend on heterogeneous responses to conflict, persuasion, stress or social change. LLMs can estimate population-average social norms accurately yet share systematic errors that limit gains from model aggregation~\cite{Eriksson2026EverydayNorms}. In synthetic populations, surface diversity may therefore exaggerate the effective behavioural heterogeneity of the simulated sample. Trait distributions and role coherence alone may overestimate the suitability of prompted personas as substitutes for human participants. Evaluations of simulated agents should instead test repeated responses to matched situations and establish whether between-persona differences are reliable, sufficiently broad and distinguishable from stochastic variation.

Several limitations constrain these conclusions. Human participants viewed visual situations whereas LLMs received textual descriptions of matched situations, so modality differences may contribute to the observed gap. The use of public-figure personas may introduce familiarity, stereotype and training-data effects that differ from those associated with newly constructed or less familiar identities. Mechanistic analyses were restricted to one open-weight model, one layer and one sparse autoencoder, and the causal intervention tested one feature-selection and perturbation regime. Personality-state questionnaires are also indirect measures of behaviour. Consequential choices, free-form social interactions, longitudinal experience and repeated observations over longer timescales will be needed to determine whether other forms of persona construction can produce stronger person-specific dynamics.

Across the models tested, prompted personas reproduced personality-consistent expression more readily than stable person-specific dynamics across situations. Systems intended to model behavioural heterogeneity may therefore require more than richer persona descriptions. Persistent memory, accumulated experience or training objectives that explicitly couple individual information to changing situations may be needed to produce differentiated and reproducible responses. Until stronger person-specific dynamics are demonstrated, prompted personas should be treated cautiously as substitutes for humans in applications that depend on such behavioural heterogeneity.
\section{Methods}

\subsection{Study design}
We examined four aspects of functional personality organisation in language-model personas: the range and geometry of situation-conditioned Big Five states; the latent structure of situation--state associations; individual differences in sensitivity to situations; and, in an open-weight model, the representation, contextual integration and causal use of trait information.

The primary behavioural analyses focused on GPT-4o-mini~\cite{hurst2024gpt}, GPT-5.2~\cite{OpenAI2025GPT52}, DeepSeek-3.2~\cite{DeepSeekAI2025DeepSeekV32}, Grok-3~\cite{xAI2025Grok3}, Qwen2.5-32B-Instruct (Qwen2.5-32B)~\cite{Qwen2025Qwen25}, Llama-3.1-8B-Instruct (Llama-3.1-8B)~\cite{LlamaTeam2024Llama3} and Phi-3-medium-4k-instruct (Phi-3-medium)~\cite{Abdin2024Phi3}. Additional analyses also included Qwen2.5-7B-Instruct, Qwen2.5-14B-Instruct, Phi-3-mini-4k-instruct and Phi-3-small-8k-instruct. Mechanistic analyses used Meta-Llama-3.1-8B Base, for which model activations and a matched layer-16 sparse autoencoder (SAE) were available.

\subsection{Models}
GPT-4o-mini, GPT-5.2, DeepSeek-3.2 and Grok-3 were accessed through an Azure-hosted OpenAI-compatible endpoint. Qwen2.5-32B-Instruct, Llama-3.1-8B-Instruct and Phi-3-medium-4k-instruct were downloaded from their respective Hugging Face repositories and served locally with vLLM. GPT-4o was used solely to construct persona descriptions and was not included in the behavioural evaluation. Mechanistic analyses used Meta-Llama-3.1-8B Base because direct activation access and a matched layer-16 OpenSAE were required.

Behavioural calls used a temperature of 0.7, top-$p$ of 0.95 and repetition penalty of 1.0. Maximum output lengths were 1,800 tokens for baseline assessments and 1,500 tokens for situation-conditioned assessments. Each assessment was generated independently three times under stochastic decoding. Persona and situation prompts, items, output format and parsing rules were held constant across models. Full identifiers and settings are provided in Supplementary Table~S2.

\subsection{Situation--state contingencies}
An SCSC describes the association between a DIAMONDS situation characteristic and a momentary Big Five state across situations. Variation in this association between participants or personas corresponds to the $P\times S_{\mathrm{spec}}$ interaction studied by~\citet{Kuper2024PersonSituation}. The five state domains crossed with eight DIAMONDS dimensions gave 40 domain--characteristic pairs. We used descriptive cross-moments to examine the structure of these pairs and multilevel random slopes to estimate individual differences in sensitivity.

\subsection{Human data and situations}
Human data were drawn from Study 1 of~\citet{Kuper2024PersonSituation}. The final sample comprised 622 U.S. adults recruited through Amazon MTurk via CloudResearch (49.36\% female; mean age 39.69 years, s.d. 12.35, range 18--82). Participants completed the 60-item Big Five Inventory-2 (BFI-2) and reported momentary states after imagining themselves in standardised pictorial situations. The original study excluded participants on the basis of age, incomplete or invariant responses, attention checks, language and comprehension of instructions.

The original Study 1 was approved by the Ethics Committee at the University of L\"ubeck; no reference or protocol number was assigned. Participants gave informed consent. The present study used only the publicly available, anonymised data and involved no new recruitment or contact with participants.

The 62 pictures in Study 1 were selected from 100 candidates using ratings from 52 experts and domain knowledge. Selection labels were not used in our analyses. Each participant contributed responses to 41–42 of the 62 situations, yielding 25,706 participant–situation combinations. Each combination comprised three facet-level observations per Big Five domain, resulting in 77,118 records for the multilevel analyses. For the state-space analyses, these observations were aggregated into 25,706 participant–situation profiles. Each model persona was assessed independently three times per situation, and item scores were averaged across generations before analysis. Each model persona was assessed independently three times per situation; the resulting item scores were averaged before analysis, giving one state profile per persona and situation.

Normative DIAMONDS scores came from a separate sample of 49 U.S. adults (42.86\% female; mean age 42.27 years, s.d. 12.81, range 23--70). A 16-item measure derived from S8* assessed Duty, Intellect, Adversity, Mating, pOsitivity, Negativity, Deception and Sociality on seven-point scales. We used the published standardised situation scores.

Momentary states were measured with the original 15-item instrument, with one six-point bipolar item for each BFI-2 facet; this instrument is not a subset of the BFI-2. The English anchors are reproduced from Supplementary Table S24 of~\citet{Kuper2024PersonSituation} in our Supplementary Information. Models received the corresponding textual situation descriptions from the original materials, without DIAMONDS scores, labels linking situations to Big Five domains or human responses. Situation identifiers, descriptions and prompts are provided in the Supplementary Information, Sections~B--C and Tables~S3--S5.

\subsection{Construction of LLM personas}
We constructed 600 identity-based personas from public figures with sufficient biographical information. Candidates spanned social domains; fictional characters, duplicates and profiles with insufficient or inconsistent information were excluded. Real identities provided semantic anchors without supplying target Big Five scores or situation labels.

Limited metadata (occupation, birthplace, birthdate and age) were converted into a third-person description and an anonymised first-person introduction. Direct identifiers were removed, and the first-person text conditioned all assessments. The final cohort approximated the human distribution of baseline Big Five scores. Persona construction, identity masking and distribution calibration are detailed in Supplementary Information, Sections~A.1--A.5.

\subsection{Questionnaires and scoring}
Model assessments followed the measurement content of Study 1. Baseline traits were assessed with the complete 60-item BFI-2 (12 items per domain; four per facet)~\cite{SotoJohn2017BFI2}. Item content and scoring direction were retained, while response labels ran from ``Very Inaccurate'' to ``Very Accurate'' to suit persona-conditioned self-description. Responses were coded from 1 to 5 and reverse-keyed where appropriate as $6-x$. Item scores were averaged across the three generations, then within domain to obtain the baseline score $T_{i,d}$ for persona $i$ and domain $d$.

For momentary states, models answered the original 15 bipolar items on integer scales from 1 to 6. Item scores were first averaged over the three independent generations, then across the three facets of each domain. The models returned one JSON score per numbered item, without explanation. We parsed the returned JSON-like object automatically and retried failed calls according to prespecified rules. The prompts, anchors, scoring maps and parsing rules are given in the Supplementary Information, Sections~B--C. Human analyses used the original Study 1 trait and state scores; human and model measures matched in item content, scoring direction and domain aggregation, apart from the stated adaptation of BFI-2 response labels.

Each persona was paired with all 62 textual situations. Prompts instructed the model to respond from the persona's first-person perspective to the 15-item state measure. Situation descriptions, items, anchors and output instructions were identical across models. The three independent generations for each persona--situation pair were averaged at the item level before domain scores were calculated.

\subsection{Momentary-state profiles}
For persona $i$ and state record $r$, the primary outcome was the vector of absolute domain scores
\[
\mathbf S_{ir}=(S_{ir,E},S_{ir,A},S_{ir,C},S_{ir,N},S_{ir,O}),
\]
on the common 1--6 scale. The record's situation is denoted by $j(r)$. Humans and model personas were independent populations; we therefore compared population distributions across the same situations, without matching individuals or subtracting their baseline traits. Baseline-relative scores $\Delta_{ir,d}=S_{ir,d}-T_{i,d}$ were considered only in supplementary sensitivity analyses and were not used for the primary PCA.

\subsection{Global personality-state geometry}
The five absolute momentary-state domain scores were standardized using the corresponding means and standard deviations of the human reference distribution. Principal-component analysis (PCA) was fitted only to the standardized human observations. Human and LLM observations were then projected into this fixed human-derived space without refitting.

In the common PC1--PC2 space, centroid displacement was the Euclidean distance from the human centroid. Dispersion was summarized by the major semi-axis of the Gaussian-reference 95\% covariance ellipse, $\sqrt{\chi^2_{2,0.95}\lambda_{\max}(\widehat\Sigma)}$, where $\widehat\Sigma$ is the covariance matrix of the two projected components. This radius was also expressed relative to the human radius. Plots showed observations, centroids, Gaussian kernel-density contours and loading vectors. Fixed subsamples were used only to render dense point clouds and contours; centroids and ellipse radii used all eligible observations. We interpreted the direction of centroid displacement relative to the human-derived loading vectors, without fitting a separate social-desirability axis. Additional details of preprocessing, PCA and dispersion calculations are provided in Supplementary Information, Sections~D.1--D.4.

Centroid differences were evaluated using two-dimensional person-cluster-robust Wald tests with source-specific sandwich covariance estimates and a $\chi^2$ reference distribution with two degrees of freedom. Holm correction was applied across the 11 model--human comparisons. Sensitivity analyses used 199,999 whole-person bootstrap resamples, retaining all situation profiles from each sampled participant or persona. The human standardization, PCA projection and observed situations were held fixed. Details are provided in Supplementary Information, Section~D.6 and Table~S27.

\subsection{Factor analysis of SCSC structure}
For each DIAMONDS dimension $k$, we centred the normative scores across the $J=62$ situations: $x^c_{jk}=x_{jk}-\bar x_k$, where $\bar x_k=J^{-1}\sum_{j=1}^{J}x_{jk}$. For participant or persona $i$, state domain $d$ and situation dimension $k$, the descriptive SCSC index was
\[
C_{idk}=\frac{1}{n_i}\sum_{r=1}^{n_i}x^c_{j(r)k}S_{ir,d},
\]
where $n_i$ is the number of state records entering this calculation. This centred cross-moment measures the association between a situation characteristic and an absolute state score; it does not use the baseline trait score $T_{i,d}$. Because the centring mean is calculated over situations, the index is not necessarily an exact within-person covariance when situation frequencies differ between individuals. The five state domains and eight situation dimensions yielded 40 indices per individual.

Exploratory factor analyses were fitted separately for each dataset with the \texttt{psych} package in R. We assessed factorability with Kaiser--Meyer--Olkin and Bartlett diagnostics and examined parallel analysis, Very Simple Structure and scree plots. To compare sources, we fitted five-factor solutions by minimum-residual factoring with oblimin rotation. SCSC definitions, factor-analytic diagnostics and alternative factor solutions are reported in Supplementary Tables~S7--S9; complete factor-loading matrices and sensitivity analyses are provided in Supplementary Fig.~S2 and Tables~S10--S12.

To quantify the concentration of each factor's salient loadings within one Big Five domain, let $\ell_{dk,f}$ be the loading of index $(d,k)$ on factor $f$, and let $N_{df}=\sum_{k=1}^{8}\mathbf 1\{|\ell_{dk,f}|>0.5\}$. For factors with at least one salient loading, we defined
\[
M_f=\frac{\max_d N_{df}}{\sum_d N_{df}},
\qquad
\mathrm{FMI}=\frac{1}{|\mathcal F_+|}\sum_{f\in\mathcal F_+}M_f,
\]
where $\mathcal F_+=\{f:\sum_dN_{df}>0\}$. Thus, FMI is the mean fraction of each factor's salient loadings belonging to its most represented domain; larger values indicate greater trait specificity.

\subsection{Multilevel models of sensitivity}
For each state domain $d$ and situation dimension $k$, we fitted the following multilevel model to the combined human and LLM data:
\[
y_{ir,d}
=
\beta_0
+
\beta_1 x_{j(r)k}^{c}
+
\beta_2 \mathrm{Source}_i
+
\beta_3 x_{j(r)k}^{c}\mathrm{Source}_i
+
u_{0i}
+
u_{1i}x_{j(r)k}^{c}
+
\varepsilon_{ir,d}.
\]
Here $y_{ir,d}$ is the state score, $x_{j(r)k}^{c}$ the mean-centred normative DIAMONDS score and $\mathrm{Source}_i$ the human or model dataset. Participant- or persona-level random intercepts and slopes were estimated jointly by maximum likelihood using \texttt{statsmodels MixedLM}. Optimizers were attempted in sequence (L-BFGS, BFGS and Powell); non-converged fits were excluded from slope extraction.

For each of 40 state--situation combinations, an omnibus likelihood-ratio test compared the full model with one omitting source-by-situation interactions while retaining the random structure. Benjamini--Hochberg correction was applied across the 40 tests, with Holm correction as sensitivity analysis; individual source coefficients formed a separate family. Model diagnostics and fixed-effect inference results are reported in Supplementary Information, Sections~F.1--F.3 and Tables~S13--S15.

\subsection{Reliability of SCSCs}
SCSC reliability was estimated from a dataset-specific random-intercept and random-slope model:
\[
y_{ir,d}
=
\beta_0
+
\beta_1 x_{j(r)k}
+
u_{0i}
+
u_{1i}x_{j(r)k}
+
\varepsilon_{ir,d}.
\]
The reliability of individual differences in situational sensitivity was computed as
\[
\mathrm{Rel}_{d,k}
=
\frac{\sigma^2_{u_1}}
{\sigma^2_{u_1}
+
\frac{\sigma^2_{\varepsilon}}{(\bar{T}-1)\sigma^2_{x_k}}}.
\]
Here $\sigma^2_{u_1}$ is random-slope variance, $\sigma^2_{\varepsilon}$ residual variance, $\sigma^2_{x_k}$ situation-characteristic variance and $\bar{T}$ the mean number of analysis records per participant or persona. For humans, $\bar{T}$ was based on the retained repeated records; for LLM personas, it was based on the 62 profiles obtained after averaging the three stochastic generations within each situation. Values were bounded to $[0,1]$.

Repeated human observations were retained as repeated records within participants. The three stochastic LLM generations for each persona--situation pair were averaged before modelling, leaving 62 aggregated situation records per persona. Complete estimates and analysis-level sample sizes are reported in the Supplementary Information, Sections~F.5--F.6.

\subsection{Random-slope variability}
Source-specific random-slope variance components quantified between-person or between-persona heterogeneity in each state--situation association. Conditional participant- or persona-level random-effect predictions were used only for descriptive distribution plots.

For all 40 combinations, source-specific Gaussian kernel-density plots displayed slope distributions against the central 95\% human interval.

Relative variability was
\[
\mathrm{RelativeVariability}_{m,d,k}
=\sqrt{\frac{\widehat{\sigma}^{2}_{u_1,m,d,k}}{\widehat{\sigma}^{2}_{u_1,\mathrm{human},d,k}}}.
\]
Here, $\widehat{\sigma}^{2}_{u_1,m,d,k}$ is the fitted random-slope variance from the source-specific model. Values below 1 indicate compression relative to humans. Trait summaries were medians across eight DIAMONDS dimensions; context summaries were medians across five state domains. Complete estimates and descriptive conditional random-effect distributions are reported in the Supplementary Information.

\subsection{Internal representations and SAE}
We analysed Meta-Llama-3.1-8B Base using the pretrained checkpoint \nolinkurl{THU-KEG/OpenSAE-LLaMA-3.1-Layer_16} (revision \texttt{6e966594}), obtained from ModelScope. A Hugging Face forward pre-hook captured the residual-stream input to zero-indexed block 16. Combining 600 personas with 62 situations produced 37,200 prompts; the final non-padding prompt-token activation was the sequence representation.

The official OpenSAE implementation used input normalization, Top-$K$ activation ($K=128$), hidden size 4,096 and 262,144 features. Encoder indices and activations were retained without log transformation. Reconstruction fidelity was checked on 200 prompts against the unmodified model and zero ablation. Validation and templates are reported in the Supplementary Information.

\subsection{Discovery and held-out analyses}
Seeded hashing assigned personas, with all their situations, to discovery ($n=427$) or identity-disjoint held-out ($n=173$) sets. In discovery data, persona-mean activations were correlated with five BFI-2 domain scores. Eligible features activated in at least 1\% of personas and had non-zero variance. After within-trait Benjamini--Hochberg correction, the 20 significant features with largest absolute correlations were retained per trait with their association direction.

Geometry was evaluated in a 50-component PCA space fitted in discovery and applied without refitting. Held-out sums of squares were decomposed into persona, situation and interaction-plus-residual components; the latter were inseparable because each cell contributed one representation. Confidence intervals used 2,000 independent persona-by-situation bootstrap resamples. Euclidean and cosine distances contrasted different personas within situations with the same persona across situations. UMAP was descriptive only.

Recoverability was tested by retesting all 100 associations and applying discovery-tuned ridge decoders to held-out personas. Metrics included $R^2$, Pearson and Spearman correlations, mean absolute error, bootstrap intervals and 2,000-permutation tests. Conditional integration models added eight focal trait-by-DIAMONDS interactions to additive Big Five and DIAMONDS terms. Joint tests were false-discovery-rate corrected across 100 assignments, and persona-grouped cross-validation estimated incremental $\Delta R^2$.

\subsection{Held-out causal intervention}
Ten seeded held-out personas were reserved for technical calibration and excluded from confirmation. Calibration compared 2-, 4- and 8-s.d. perturbations; an 8-s.d. intervention at the final four prompt-token positions changed responses while preserving validity. The frozen confirmatory design used 100 non-calibration personas, 12 seeded situations, five traits, 20 selected features per trait, greedy decoding and one generation per condition.

Positive perturbations added eight population standard deviations in the discovery association direction; negative perturbations reversed the signs. For each selected feature, the 500 nearest eligible non-selected features were ranked by activation-rate and log-variability differences, and one was sampled with a fixed seed. Controls inherited target direction and their decoder contribution was rescaled to match the target residual-stream norm. The official encode--modify--decode path preserved the reconstruction residual. Each persona--situation cell had a baseline plus positive and negative target and control conditions for every trait, yielding $100\times12\times(1+5\times4)=25{,}200$ generations.

Outputs were scored with the 15-item state measure. Changes from paired baseline were signed so increases under positive and decreases under negative intervention represented the hypothesized direction. The primary contrast was signed target minus matched-control change, equally weighted across traits and directions within each persona--situation cell. Confidence intervals used 5,000 crossed persona-by-situation bootstrap resamples. Before examining the confirmatory outcomes, we defined equivalence bounds of $\pm0.15$ points on the six-point state scale. This researcher-defined bound corresponds to 3\% of the full scale range and represented the largest target-over-control difference that we
would regard as practically negligible in this assay. Because no externally validated smallest important difference is available for this intervention contrast, we evaluated the robustness of the equivalence conclusion using narrower ($\pm0.10$) and wider ($\pm0.20$) bounds. Equivalence required the entire 95\% confidence interval to lie within the corresponding bounds. The frozen contract, diagnostics and quality checks are reported in the Supplementary Information.

Trait-associated features were discovered using a natural-language persona--situation representation prompt. The causal intervention used a separate 15-item questionnaire-response prompt that returned structured JSON state scores. All baseline, target-feature and matched-control conditions used the same questionnaire prompt. The intervention was therefore a cross-prompt test of whether discovery-associated features transferred to trait-directed control during structured situation-conditioned state reporting.

\subsection{Statistics and reproducibility}
Tests were two-sided unless specified. Mixed models used maximum likelihood and required an explicit convergence flag; fixed effects have 95\% Wald intervals. Multiplicity correction was applied within prespecified families. Representation and intervention uncertainty respected crossed persona-by-situation sampling rather than treating generations as independent. Specifications and diagnostics are reported in the Supplementary Information.

The simulations used fixed personas and situations rather than a power-based human-subject design. Behavioural analyses covered all evaluated models; mechanistic results are specific to Meta-Llama-3.1-8B Base and its matched SAE. Software, checkpoints, decoding and compute details are reported in the Supplementary Information.

\section*{Data Availability}
The human comparison data and situation materials were obtained from Study 1 of~\citet{Kuper2024PersonSituation}. Derived LLM response data, analysis-ready tables and source data underlying the figures are available from the corresponding author on reasonable request.

\section*{Code Availability}
Analysis and figure-generation code are available at
\url{https://github.com/qingyuecai247-glitch/prompted-persona}.

\section*{Funding}
This work was supported by the Beijing Nova Program
(Grant No. 202604841294 to X.Z.).

\section*{Author Contributions}
\noindent
\textbf{Qingyue Cai:} Experimental design, methodology development, data curation, statistical analysis, interpretation of results, visualisation, and manuscript writing.\\
\textbf{Xixian Yong:} Experimental design, methodology development, conducting experiments, data curation, visualisation, and manuscript writing.\\
\textbf{Jianxun Lian:} Advising.\\
\textbf{Liming Jiang:} Advising.\\
\textbf{Xiao Zhou:} Research supervision and manuscript revision.

\section*{Competing Interests}
The authors declare no competing interests.

\section*{Supplementary Information}
Supplementary Information is available for this paper.

\clearpage
\bibliographystyle{refstyle}
\bibliography{references}

\end{document}